\pdfoutput=1
\documentclass[10pt,twocolumn,letterpaper]{article}

\usepackage[pagenumbers]{cvpr}

\usepackage{microtype}
\newcommand{\std}[1]{\textsubscript{\scriptsize$\pm$#1}}

\usepackage{amsmath}
\usepackage{colortbl} 

\usepackage{tabularx} 
\usepackage{multirow}
\usepackage{float} 

\newcommand{\method}{ProBE}
\newcommand{\methodfull}{\textbf{Pro}bing-\textbf{B}ased \textbf{E}nvironment Adaptation for VLAs}
\usepackage{pifont} 
\newcommand{\cmark}{\ding{51}}
\newcommand{\xmark}{\ding{55}}
\newcommand\blfootnote[1]{\begingroup\renewcommand\thefootnote{}\footnotetext{#1}\endgroup}

\definecolor{cvprblue}{rgb}{0.21,0.49,0.74}
\usepackage[pagebackref,breaklinks,colorlinks,allcolors=cvprblue]{hyperref}

\def\confName{CVPR}
\def\confYear{2027}

\title{Demonstration-Free VLA Adaptation by \\ Inferring Actions from Task-Agnostic Probing}

\author{\fontsize{10.95}{13.6}\selectfont Donghyun Shin$^{1,*}$ \hspace{0.6em} Jimin Ryu$^{1,*}$ \hspace{0.6em} Byeonghwi Kim$^{1}$ \hspace{0.6em} Yejun Kim$^{2}$ \hspace{0.6em} Seongwon Cho$^{1}$ \hspace{0.6em} Jonghyun Choi$^{1,\dagger}$\\[4pt]
\fontsize{10.95}{13.6}\selectfont $^{1}$Seoul National University \quad $^{2}$Sungkyunkwan University
}

\begin{document}
\maketitle
\blfootnote{$^{*}$Equal contribution. \quad Contact: \texttt{jonghyunchoi@snu.ac.kr}}
\blfootnote{$^{\dagger}$JC is with ECE, IPAI and ASRI in SNU and a corresponding author.}
\begin{abstract}
Vision-language-action (VLA) policies degrade under different deployment configurations such as repositioned cameras or reoriented robot bases even when tasks remain unchanged.
Adapting to new configurations often requires new demonstrations. 
Some demonstration-free methods instead train auxiliary predictors that adapt the policy's representations while leaving the task action expert unchanged.
To address these, we propose \methodfull{} (\method{}), which combines policy-based inverse dynamics learning from task-agnostic probing with task-preserving layer regularization. 
A robot records its actions and resulting observations during simple motions in the new configuration. 
The policy then learns inverse dynamics by inferring executed actions from observation pairs with the same action expert used for manipulation. 
To retain manipulation skills, we allow layers likely to encode knowledge common to manipulation and inverse dynamics to adapt more freely, while tempering the others.
Without demonstrations, \method{} improves average success rates of 54.0\% $\to$ 87.7\% across six configuration changes in LIBERO and 54.2\% $\to$ 92.4\% on a real UR10e robot. [\href{https://donghyun1228.github.io/projects/probe/}{Project page}]
\end{abstract}
\vspace{-1em}

\section{Introduction}
\label{sec:intro}
Vision-language-action (VLA) models can perform diverse manipulation tasks from visual observations and language instructions~\cite{kim2024openvla,intelligence2025pi05}. 
However, policies trained in one deployment configuration often fail in another, even when the tasks remain unchanged~\cite{kang2026dart,li2026fla}.
For instance, repositioning the camera changes the observations for the same motion, and reorienting the robot base requires a policy to produce the corresponding changed actions, so both alter the observation--action mapping that the policy has learned.
A natural approach is to collect demonstrations in the new configuration and train the policy on them, but this is required for every task whenever the configuration changes, making adaptation costly.
Recent methods reduce this to a few demonstrations, either by transferring domain-specific updates extracted from them across tasks~\cite{kang2026dart} or by applying lightweight low-rank updates to visual representations \cite{li2026fla}.
Even these few data, nonetheless, need a teleoperation interface and a skilled operator, which may not be available whenever the robot is deployed in a new configuration.

\begin{figure}[t!]
\centering
\includegraphics[width=\columnwidth]{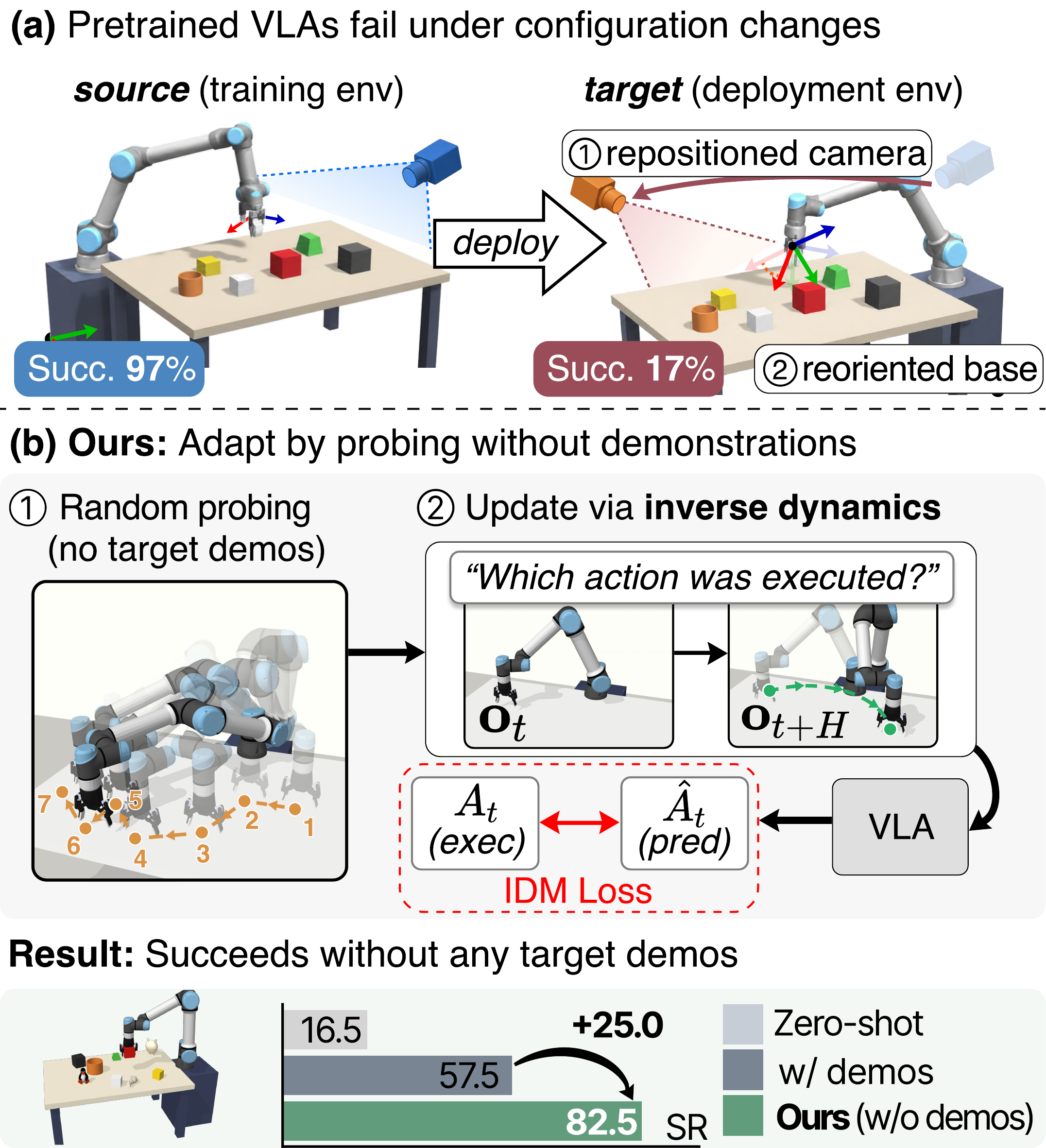}
\caption{
    \textbf{Adapting a VLA policy to new configurations without demonstrations.}
    (a) A policy fails when the camera is repositioned or the robot base is reoriented.
    (b) The robot executes random probing motions and learns inverse dynamics by inferring executed actions from observation pairs, adapting the policy to the new configuration.
    Without target demonstrations, our method outperforms the state-of-the-art demonstration-based method~\cite{kang2026dart} on the largest camera and robot base changes in LIBERO.
}
\label{fig:overview}
\end{figure}

To avoid this requirement, demonstration-free alternative approaches adapt policies using autonomous, unlabeled interaction data (\eg, exploratory motions, or task-execution trajectories) collected by the robot in the target configuration.
For example, in-context methods~\cite{wang2026icwm,zhang2026selfadaptive} keep the policy parameters fixed and condition the policy on observations and actions collected in the target configuration so that its predictions reflect the current configuration.
However, learning this in-context mapping requires exposing the policy to diverse configurations during training, and generalization degrades when the target configuration deviates substantially from the variations anticipated at training time.
By contrast, test-time training methods adapt directly to the target configuration by updating the policy with a self-supervised objective~\cite{hansen2021pad,yoneda2022ila,yang2023movie,zhang2026tttvla, worldagen2026}, such as inverse dynamics~\cite{hansen2021pad,yoneda2022ila}, forward dynamics~\cite{yoneda2022ila,yang2023movie,worldagen2026}, or state grounding~\cite{zhang2026tttvla}, and thus do not need to see diverse configurations during training.
Yet these methods optimize self-supervised objectives through auxiliary prediction heads, adapting the policy's representations without directly updating its action generator~\cite{sun2020ttt,liu2021ttt,du2018adapting}.
While this can help the policy adapt to changes in visual observations, it may be insufficient when the new configuration also requires different actions.
This can be particularly problematic for VLA models, where the action expert carries much of the policy's knowledge~\cite{intelligence2025pi05,grant2026features} but remains unchanged~\cite{zhang2026tttvla,worldagen2026}.

We instead ask whether the policy itself can make the self-supervised prediction through its existing action expert. 
Manipulation generates actions to produce an intended motion, while inverse prediction estimates actions that produced an observed motion.
Both depend on how motion in the observations relates to commands under the deployment configuration.
Prior work shows transfer between related language tasks through a common network and output layer~\cite{johnson2017google,sachan2018parameter}, and improvements in manipulation with VLAs from co-training on diverse prediction tasks~\cite{intelligence2025pi05}.
Motivated by these findings, we hypothesize that learning the changed observation--action relationship through the policy's action expert can also benefit manipulation more effectively than learning it in a separate branch. 
Realizing this benefit requires improving the common mapping without disrupting the other manipulation skills supported by the same expert, which the prediction objective does not directly assess~\cite{kirkpatrick2017ewc,li2018l2sp}.

To meet these requirements, we propose \methodfull{} (\method{}), which adapts the VLA policy to a new configuration by having it infer the actions behind observed changes, a self-supervised prediction known as inverse dynamics, while guiding the updates to retain what it learned from demonstrations.
The robot collects interaction data, which we call probing data, by executing simple task-agnostic motions.
In its original, source configuration, we train the policy jointly on this data and demonstrations, so that it learns this self-supervised prediction, inverse dynamics modeling (IDM), alongside manipulation.
In a new, target configuration, we selectively update the policy's parameters through IDM alone on the probing data collected above.
To guide these updates, we draw on analyses of language models that identify neurons shared across capabilities and neurons specific to one~\cite{tang2024language,huo2024mmneuron}.
Layers whose neurons are largely shared by manipulation and IDM, which likely carry the observation--action mapping, are allowed to adapt more, while layers specific to manipulation change less.

In simulation, we evaluate \method{} on LIBERO~\cite{liu2023libero} under three viewpoint shifts and three action-frame rotations, which emulate camera repositioning and base reorientation.
The former swing the third-person camera around the workspace by increasing offsets, and the latter rotate the actions' coordinate frame by $10^{\circ}$, $20^{\circ}$, and $30^{\circ}$ about the vertical axis.
On a real robot, we evaluate it under a viewpoint shift combined with an action-frame rotation.
Without target demonstrations, \method{} raises the average success rate of the zero-shot policy from 54.0\% to 87.7\% in simulation and from 54.2\% to 92.4\% on the real robot.
It surpasses the strongest baseline, DART~\cite{kang2026dart}, which adapts with target demonstrations, by 11.7 and 27.1 percentage points (pp).

\begin{figure*}[!t]
\centering
\includegraphics[width=\textwidth]{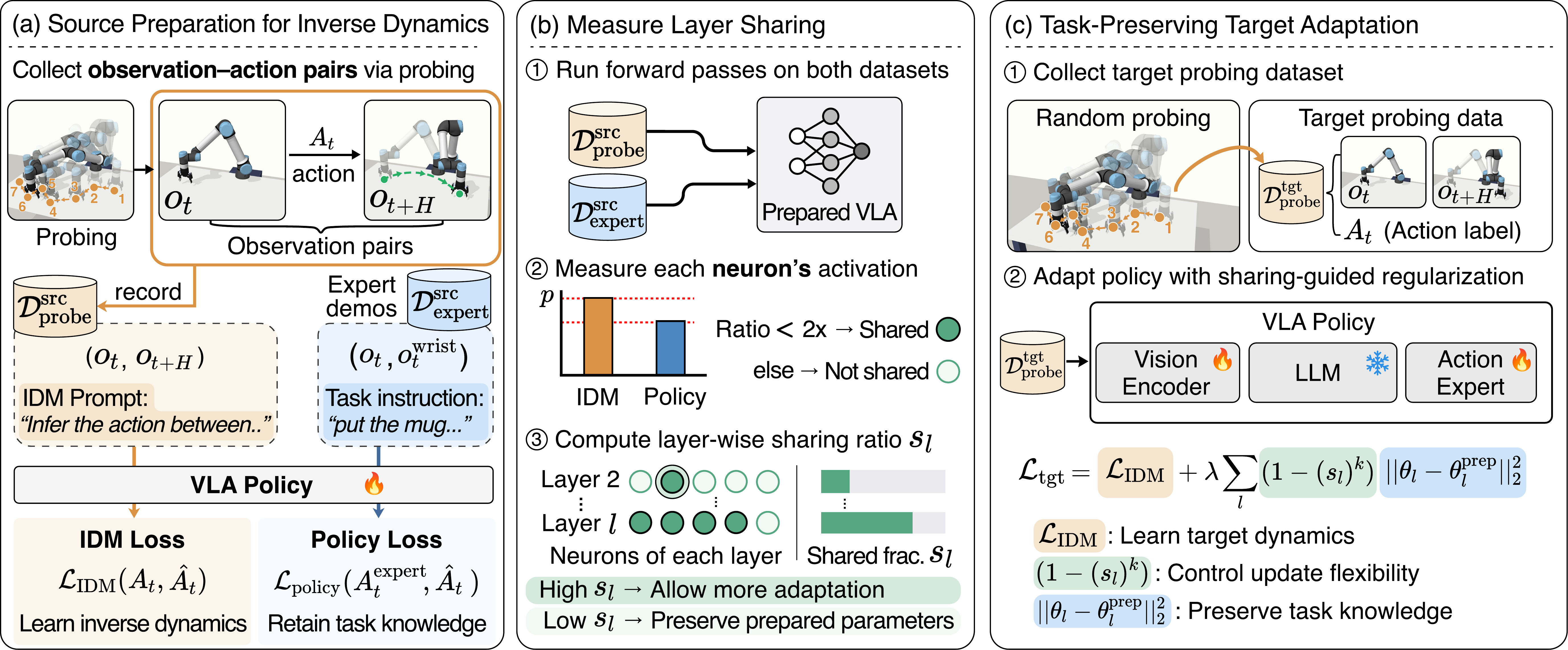}
\caption{
    \textbf{Overview of our approach.}
    (a) We jointly train the source VLA on two datasets, each with its own loss.
    On probing data, it predicts the executed actions from an observation pair given an IDM prompt.
    On expert demonstrations, it predicts the expert actions given a task instruction.
    (b) We then run the prepared policy on both datasets.
    For each neuron, we measure how often it is activated during task execution and during IDM.
    The sharing ratio of a layer is the fraction of its neurons with similar frequencies in both, within a factor of two.
    (c) In the target configuration, we adapt the policy with the IDM loss alone on target probing data.
    We freeze the LLM and regularize each remaining layer toward its prepared parameters.
    The lower the sharing ratio, the stronger the regularization, preserving task knowledge.
}
\label{fig:method}
\end{figure*}

\section{Related Work}
\label{sec:related_work}

\paragraph{Robustness to configuration changes.}
\hspace{-0.5em}VLAs~\cite{kim2024openvla,octo2024,intelligence2025pi05} are typically trained or fine-tuned in a fixed configuration and degrade when it changes, even when the tasks remain the same.
Such changes include viewpoint shifts, where a repositioned camera alters the observations~\cite{fei2025libero,kang2026dart,li2026fla}, and action-execution shifts, where the same action produces a different motion due to actuation bias, calibration offsets \cite{lian2026reflective,zhang2026selfadaptive}, or a reoriented robot base.
To make policies robust to viewpoint shifts, prior work augments training data with synthesized novel views~\cite{tian2024view}, aligns features across views~\cite{anyviewdex2026,lee2026warpvla}, or transforms test-time observations into the training view~\cite{heo2026anycamvla}.
Camera-centric methods also target viewpoint shifts by predicting actions in the camera frame and converting them with known or estimated camera-to-base transforms~\cite{zhang2026ocvla,li2026camvla}.
These methods primarily address changes that are evident in the current observation or captured by known camera geometry, whereas an action-execution shift may not be apparent from a single observation but can instead be identified by observing how executed actions affect subsequent observations.
\method{} instead learns from how the robot's own actions change its observations in the deployment configuration, without relying on known camera geometry, and thus handles both viewpoint shifts and action-frame rotations.

\vspace{-0.75em}\paragraph{Demonstration-based adaptation.}
\hspace{-0.5em}A straightforward approach to adaptation is to fine-tune the policy on demonstrations in the deployment configuration~\cite{kim2024openvla, octo2024}, but collecting them requires substantial time and human effort.
To reduce this burden, recent methods adapt through only a few demonstrations while keeping the policy from overfitting to them.
For example, DART \cite{kang2026dart} keeps and transfers only the configuration-specific part of the update across tasks, FLA \cite{li2026fla} updates only the visual encoder, and Robotic Steering \cite{mitra2026robotic} updates only a selected subset of attention heads.
Even so, it is often hard to set up teleoperation hardware in some environments, making it difficult to obtain even a single demonstration.
\method{}, however, requires no demonstrations in deployment configurations and adapts using only data that it collects autonomously through simple motions.

\vspace{-0.75em}\paragraph{Demonstration-free adaptation.}
Instead of costly teleoperation, other methods adapt from data that the robot collects on its own in the deployment environment, which requires no human operator.
For example, in-context methods infer properties of the deployment configuration, such as terrain \cite{kumar2021rma}, physical dynamics \cite{li2026scout}, camera viewpoint and embodiment \cite{wang2026icwm}, or actuation bias and calibration offsets \cite{lian2026reflective,zhang2026selfadaptive}, from observations and actions collected there, without updating their parameters.
This inference is learned in advance on data spanning many configurations, so the policy may fail when the deployment configuration falls outside those seen in training.
Test-time training methods can handle unseen configurations by updating part of the model at deployment with a self-supervised objective \cite{sun2020ttt,hansen2021pad,yoneda2022ila,yang2023movie,zhang2026tttvla,worldagen2026},
but they compute this objective in a separate prediction branch, so only the part of the policy shared with this branch may be adapted.
Moreover, the objective provides no supervision for the task itself, so nothing prevents these updates from degrading the policy~\cite{liu2021ttt}.
In contrast, \method{} learns inverse dynamics with the policy itself, including the action expert that also produces task-relevant actions, so that adaptation directly updates the observation--action mapping.
It also applies strong regularization to layers with lower neuron activation overlap between manipulation and IDM, which helps the policy preserve what the policy learned from demonstrations.

\section{Approach}
\label{sec:approach}
A configuration change alters how observations map to actions even if the tasks remain unchanged, so adaptation should update this mapping while preserving task knowledge learned from demonstrations.
In each configuration, the robot collects probing data by executing simple task-agnostic motions (\cref{sec:probing}).
In the source configuration, we train the policy itself to predict the action executed between two observations in these data (\cref{sec:idm}).
Since the same network performs this inverse dynamics modeling (IDM) and manipulation, adapting it with IDM in the target configuration directly changes how the policy produces actions.
We regularize these updates according to the fraction of each layer's neurons that are shared between manipulation and IDM (\cref{sec:adaptation}).
Layers with many shared neurons likely carry the observation--action mapping and adapt more, while the other layers change less to preserve task knowledge.
~\cref{fig:method} illustrates the overview, from source training through sharing measurement to target adaptation.
We describe our method in the subsequent sections.

\subsection{Formulation}
\label{sec:formulation}

Let $\mathcal{E}^{\mathrm{src}}$ and $\mathcal{E}^{\mathrm{tgt}}$ denote the source training environment and the target deployment environment, respectively.
Both share the same tasks, but $\mathcal{E}^{\mathrm{tgt}}$ differs in configuration, such as a repositioned camera or a reoriented robot base.
Before deployment, we assume access to $\mathcal{E}^{\mathrm{src}}$, a source policy $\pi^{\mathrm{src}}$ that already performs the tasks, and expert demonstrations $\mathcal{D}_{\mathrm{expert}}^{\mathrm{src}}$ used to train it.
In $\mathcal{E}^{\mathrm{tgt}}$, we do not have expert demonstrations, teleoperation interfaces, or task-success signals, and the robot can interact with the environment on its own.
Our goal is to obtain a policy $\pi^{\mathrm{tgt}}$ that performs the same tasks in $\mathcal{E}^{\mathrm{tgt}}$ without target demonstrations.

The policy $\pi$ generates an action chunk $A_t = (a_t, \dots, a_{t+H-1})$ of length $H$, conditioned on an observation $o_t$ and a text prompt $\ell$.
Following the flow-matching formulation~\cite{lipman2023flow,black2024pi0,intelligence2025pi05}, we train the policy with a loss denoted by $\mathcal{L}_{\mathrm{FM}}(A_t \mid o_t,\ell)$.

\subsection{Task-Agnostic Environment Probing}
\label{sec:probing}
In $\mathcal{E}^{\mathrm{tgt}}$, the only data available for adaptation are those the robot collects on its own, which capture how actions change observations under the new configuration.
To let the policy learn from such data, we train it before deployment to perform IDM on the same kind of data in $\mathcal{E}^{\mathrm{src}}$.
We collect these data in both environments by moving the robot between random waypoints without any knowledge of the tasks, and refer to them as probing data.
Similar to prior work~\cite{di2022learning,wang2026icwm}, we sample each waypoint from a collision-free region above the work surface around the initial end-effector position.
The end effector moves to the waypoint within this region with its orientation fixed and the gripper open, and a new waypoint is sampled once it arrives, until the probing budget is exhausted.

Formally, the probing data in each environment $e\in\{\mathrm{src},\mathrm{tgt}\}$ form $\mathcal{D}_{\mathrm{probe}}^{e}=\{(o_t^{e},a_t^{e},o_{t+1}^{e})\}_{t=0}^{b-1}$, where $a_t^{e}$ is the executed action in the policy's action space, $o_t^{e}$ and $o_{t+1}^{e}$ are the observations before and after it, and $b$ is the probing budget in control steps (more details in \cref{supp:setup}).

\subsection{Source Preparation for Inverse Dynamics}
\label{sec:idm}
We prepare $\pi^{\mathrm{src}}$ for adaptation by training it to perform IDM, a self-supervised objective for learning from interaction~\cite{pathak2017icml,agrawal2016poke}, on $\mathcal{D}_{\mathrm{probe}}^{\mathrm{src}}$ with the same network it uses for manipulation, including its action expert.
From these data, we sample $H$-step segments $(o_t,A_t,o_{t+H})$, where $A_t=(a_t,\dots,a_{t+H-1})$ are the intervening actions.
We condition the policy on the concatenated visual tokens of $o_t$ and $o_{t+H}$~\cite{agrawal2016poke,lynch2020learning}.
The two observations reveal the net motion over the segment but not when it occurs, as many action sequences lead from $o_t$ to $o_{t+H}$.
We thus supervise only the average of the intervening actions, $\bar A_t=\frac{1}{H}\sum_{k=0}^{H-1}a_{t+k}$, excluding the gripper, and leave the distribution of this net motion over the $H$ steps unconstrained.
We retain the policy's flow-matching formulation and define
\begin{equation}
\mathcal{L}_{\mathrm{IDM}}(\mathcal{D}_{\mathrm{probe}}^{\mathrm{src}})
\!=\!
\mathbb{E}_{\mathcal{D}_{\mathrm{probe}}^{\mathrm{src}}}
\!\big[
\mathcal{L}_{\mathrm{FM}}(\bar A_t \,|\, o_t,o_{t+H},\ell_{\mathrm{IDM}})
\big],
\label{eq:probe}
\end{equation}
where $\mathcal{L}_{\mathrm{FM}}$ is the policy's flow-matching loss~\cite{lipman2023flow,black2024pi0,intelligence2025pi05} for generating an action chunk from the given conditions, applied here to the average of the generated chunk, and $\ell_{\mathrm{IDM}}$ is a fixed text prompt that asks for the intervening actions in place of the task instruction.

To retain the policy's manipulation ability, we also continue to train it on the original policy objective~\cite{intelligence2025pi05}
\begin{equation}
\mathcal{L}_{\mathrm{policy}}(\mathcal{D}_{\mathrm{expert}}^{\mathrm{src}})
=
\mathbb{E}_{\mathcal{D}_{\mathrm{expert}}^{\mathrm{src}}}
\big[
\mathcal{L}_{\mathrm{FM}}\big(A_t \mid o_t,\ell_{\mathrm{task}}\big)
\big],
\label{eq:policy}
\end{equation}
where $A_t$ is the demonstrated action chunk and $\ell_{\mathrm{task}}$ is the task instruction.
We obtain the prepared policy $\pi^{\mathrm{prep}}$ by fine-tuning $\pi^{\mathrm{src}}$ to minimize
\begin{equation}
\mathcal{L}_{\mathrm{prep}}
=
\mathcal{L}_{\mathrm{IDM}}(\mathcal{D}_{\mathrm{probe}}^{\mathrm{src}})
+
\mathcal{L}_{\mathrm{policy}}(\mathcal{D}_{\mathrm{expert}}^{\mathrm{src}}).
\label{eq:preparation}
\end{equation}
The prepared policy performs both manipulation and IDM, so it can be adapted in $\mathcal{E}^{\mathrm{tgt}}$ with $\mathcal{D}_{\mathrm{probe}}^{\mathrm{tgt}}$ alone.

\subsection{Task-Preserving Target Adaptation}
\label{sec:adaptation}
Starting from $\pi^{\mathrm{prep}}$, we obtain $\pi^{\mathrm{tgt}}$ by minimizing the IDM loss of \cref{eq:probe} on $\mathcal{D}_{\mathrm{probe}}^{\mathrm{tgt}}$ in place of $\mathcal{D}_{\mathrm{probe}}^{\mathrm{src}}$.
Since IDM and manipulation share the network, this updates the observation--action mapping the policy uses to act.
Unlike in source preparation, $\mathcal{E}^{\mathrm{tgt}}$ provides no demonstrations, so $\mathcal{L}_{\mathrm{policy}}$ is unavailable and these updates may overwrite the task knowledge that IDM does not require.
To limit this, we freeze the LLM, which interprets the task instructions~\cite{grant2026features}, and regularize each remaining layer toward $\pi^{\mathrm{prep}}$ with its own strength, as a soft form of layer freezing~\cite{li2018l2sp}.

We set the strength of each layer according to what it encodes.
In layers that encode the observation--action mapping both capabilities rely on, IDM updates can also improve manipulation, whereas in layers that encode knowledge of the tasks, they bring no such benefit and may overwrite it.
Since what a layer encodes cannot be observed directly, we use the overlap in neuron activations between the two capabilities as a proxy, following neuron-level analyses of language models~\cite{tang2024language,huo2024mmneuron,kargaran2025programming}.

We define the activation probability of an MLP neuron as the fraction of tokens for which its gate pre-activation is positive.
We measure this probability for each neuron of $\pi^{\mathrm{prep}}$ in two runs, manipulation on a subset of $\mathcal{D}_{\mathrm{expert}}^{\mathrm{src}}$ and IDM on a subset of $\mathcal{D}_{\mathrm{probe}}^{\mathrm{src}}$.
We consider a neuron active if its activation probability exceeds a threshold in either run, and shared if its probabilities in the two runs differ by less than a factor of two, or capability-specific otherwise.
The sharing ratio $s_l$ of layer $l$ is the fraction of its active neurons that are shared (see \cref{supp:sharing} for details).
A layer with a high sharing ratio likely encodes the observation--action mapping and is regularized less, whereas a layer with a low ratio has more neurons specific to manipulation (\cref{sec:sharing_analysis}) and is regularized more.
We call this sharing-guided regularization.
Formally, let $\theta_l$ and $\theta_l^{\mathrm{prep}}$ denote the parameters of each layer $l$ of the vision encoder and action expert in the policy being adapted and in $\pi^{\mathrm{prep}}$, respectively.
We define it as
\begin{equation}
\mathcal{R}(\theta)
=
\sum_l \big[1-(s_l)^k\big]\,\big\|\theta_l-\theta_l^{\mathrm{prep}}\big\|_2^2,
\label{eq:reg}
\end{equation}
where the weight $1-(s_l)^k$ decreases with the sharing ratio, and a larger $k>0$ concentrates weaker regularization on the most shared layers.
The final objective for target adaptation adds this regularization to the IDM loss,
\begin{equation}
  \mathcal{L}_{\mathrm{tgt}}
  =
  \mathcal{L}_{\mathrm{IDM}}(\mathcal{D}_{\mathrm{probe}}^{\mathrm{tgt}})
  +\lambda\,\mathcal{R}(\theta),
  \label{eq:target}
\end{equation}
where $\lambda$ controls the regularization strength as a balancing hyperparameter.
We compute these ratios once before deployment, so target adaptation requires no source data.

\begin{table*}[!t]
\centering
\caption{
    \textbf{Success rate (\%) on LIBERO across six configuration changes.}
    Mean over all 40 LIBERO tasks, with the standard deviation over three evaluation seeds as a subscript.
    Action-frame rotation rotates the action frame about the vertical axis by the given angle, and the small, medium, and large viewpoint shifts move the third-person camera by increasing offsets.
    Average is the mean over the six configuration changes.
    The best results are in \textbf{bold} and second-best are \underline{underlined}.
    All methods start from the released $\pi_{0.5}$-LIBERO checkpoint, also used as the zero-shot policy, and all baselines are run in our setting.
    Methods are grouped by whether they require demonstrations in the target configuration or adapt without them.
    Interestingly, the proposed \method{} even outperforms methods using demonstrations.
}
\vspace{-0.5em}
\label{tab:main}
\small
\setlength{\tabcolsep}{4pt}
\renewcommand{\arraystretch}{1.05}
\begin{tabularx}{\textwidth}{>{\raggedright\arraybackslash}p{2.0cm}*{7}{>{\centering\arraybackslash}X}}
\toprule
\multirow{2}{*}[-0.4ex]{\textbf{Method}}
& \multicolumn{3}{c}{\textbf{Action-frame rotation}}
& \multicolumn{3}{c}{\textbf{Viewpoint shift}}
& \multirow{2}{*}[-0.4ex]{\textbf{Average}} \\
\cmidrule(lr){2-4}\cmidrule(lr){5-7}
& $10^{\circ}$ & $20^{\circ}$ & $30^{\circ}$ & Small & Medium & Large & \\
\cmidrule(lr){1-8}
Zero-shot & 86.0\std{0.7} & 53.1\std{0.6} & 21.3\std{0.5} & 88.4\std{0.1} & 63.5\std{0.5} & 11.7\std{0.4} & 54.0\std{0.2} \\
\cmidrule(lr){1-8}
\multicolumn{8}{l}{\textit{Demonstration-based methods}} \\
FLA~\cite{li2026fla}          & 88.8\std{0.3} & 64.5\std{1.0} & 30.1\std{0.6} & 90.7\std{0.6} & 73.5\std{0.5} & 47.6\std{0.6} & 65.9\std{0.2} \\
RETAIN~\cite{yadav2026retain} & 89.1\std{0.4} & 75.6\std{0.9} & \underline{55.7}\std{0.6} & 79.1\std{0.9} & 64.0\std{0.3} & 42.9\std{0.6} & 67.7\std{0.1} \\
DART~\cite{kang2026dart}      & \underline{91.8}\std{0.1} & \underline{77.2}\std{1.0} & 53.7\std{0.5} & \underline{91.3}\std{0.5} & \underline{80.9}\std{0.7} & \underline{61.3}\std{0.6} & \underline{76.0}\std{0.4} \\
\cmidrule(lr){1-8}
\multicolumn{8}{l}{\textit{Demonstration-free methods}} \\
WorldAgen~\cite{worldagen2026} & 85.8\std{0.7} & 50.4\std{0.9} & 20.9\std{1.1} & 89.3\std{0.5} & 59.3\std{0.1} & 20.6\std{0.2} & 54.4\std{0.1} \\
ILA~\cite{yoneda2022ila}      & 86.2\std{0.4} & 53.8\std{0.6} & 22.2\std{0.4} & 89.7\std{0.5} & 66.7\std{1.2} & 22.3\std{0.4} & 56.8\std{0.2} \\
MoVie~\cite{yang2023movie}    & 85.8\std{0.5} & 51.4\std{0.2} & 21.8\std{0.8} & 89.0\std{0.4} & 72.5\std{0.2} & 61.2\std{0.6} & 63.6\std{0.1} \\
\rowcolor{gray!12} \textbf{\method{} (Ours)} & \textbf{95.0}\std{0.3} & \textbf{93.6}\std{0.4} & \textbf{91.9}\std{0.6} & \textbf{91.4}\std{0.1} & \textbf{81.2}\std{0.1} & \textbf{73.0}\std{0.8} & \textbf{87.7}\std{0.1} \\
\bottomrule
\end{tabularx}
\vspace{-0.5em}
\end{table*}

\begin{table}[!t]
\centering
\caption{
    \textbf{Real-world configuration change.}
    Task success rates (\%) over 36 trials per task under a composite configuration change that combines a viewpoint shift with a $30^{\circ}$ action-frame rotation.
}
\vspace{-0.5em}
\label{tab:real_world}
\small
\setlength{\tabcolsep}{2.5pt}
\renewcommand{\arraystretch}{1.12}
\begin{tabularx}{\columnwidth}{l*{5}{>{\centering\arraybackslash}X}}
\toprule
\multirow{2}{*}[-0.4ex]{\textbf{Method}} & \multicolumn{4}{c}{\textbf{Task}} & \multirow{2}{*}[-0.4ex]{\textbf{Avg.}} \\
\cmidrule(lr){2-5}
 & Stack & Stapler & Lemon & Hang & \\
\midrule
Zero-shot & 38.9 & 55.6 & 77.8 & 44.4 & 54.2 \\
\midrule
MoVie~\cite{yang2023movie} & 44.4 & 66.7 & 69.4 & 41.7 & 55.6 \\
DART~\cite{kang2026dart} & 63.9 & 66.7 & 63.9 & 66.7 & 65.3 \\
\rowcolor{gray!12} \textbf{\method{} (Ours)} & \textbf{88.9} & \textbf{94.4} & \textbf{100.0} & \textbf{86.1} & \textbf{92.4} \\
\bottomrule
\end{tabularx}
\vspace{-1.5em}
\end{table}

\section{Experiments}
\label{sec:experiments}

\subsection{Experimental Setup}
\label{sec:setup}

\paragraph{Benchmarks.}
We evaluate \method{} in simulation on all 40 tasks of the four LIBERO suites (Spatial, Object, Goal, and LIBERO-10)~\cite{liu2023libero}, using the standard setup as the source configuration and six target configurations.
Each task runs from its 50 predefined initial states, giving 2,000 episodes per evaluation seed.
We report success rates averaged over three evaluation seeds for \cref{tab:main} and from a single seed for the analyses in \cref{sec:analysis}, all in LIBERO.
In the real world, we evaluate four tasks on a UR10e arm in one target configuration with 36 trials per task, and collect 96 source demonstrations of these tasks.
The tasks are stacking cubes (Stack), pressing a stapler (Stapler), placing a lemon on a plate (Lemon), and hanging tape on a hook (Hang).

\vspace{-1em}\paragraph{Configuration changes.}
In simulation, we emulate a repositioned camera with the small, medium, and large viewpoint shifts from DART~\cite{kang2026dart}, which move the third-person camera by increasing offsets from its source pose.
We emulate a reoriented robot base by rotating the policy's output actions about the vertical axis by $10^{\circ}$, $20^{\circ}$, and $30^{\circ}$ before execution, and refer to these changes as action-frame rotations.
In the real world, we reposition the third-person camera and also apply a $30^{\circ}$ action-frame rotation.

\vspace{-0.75em}\paragraph{Probing data collection.}
We collect probing data with the random-waypoint procedure of \cref{sec:probing}.
In simulation, the robot probes at 20~Hz in each task's initial scene, collecting 1,250 frames per task for the source and each target configuration.
This amounts to 50,000 frames (about 42 minutes) per configuration.
In the real world, the robot probes at 30~Hz in the workspace with the objects removed, collecting about 18,000 frames (10 minutes) per configuration.

\vspace{-0.75em}\paragraph{Implementation details.}
We use $\pi_{0.5}$~\cite{intelligence2025pi05} as the base policy, with the released $\pi_{0.5}$-LIBERO checkpoint (96.9\% source success) as $\pi^{\mathrm{src}}$ in simulation and $\pi_{0.5}$ fine-tuned on our source demonstrations in the real world.
Source preparation (\cref{eq:preparation}) runs for 10k updates with a learning rate of $1\times10^{-5}$, and all six target configurations in simulation share a single prepared policy.
Target adaptation (\cref{eq:target}) runs for 10k updates in simulation and 1k updates in the real world with a learning rate of $5\times10^{-5}$.
We set $k=10$, and $\lambda=5\times10^{-3}$ for viewpoint shifts, including the combined change in the real world, and $\lambda=5\times10^{-2}$ for action-frame rotations.
More details are in \cref{supp:impl}.

\vspace{-0.75em}\paragraph{Baselines.}

All methods start from the same $\pi^{\mathrm{src}}$ and apply their own source-side training where required, as \method{} does with source preparation.
We also report $\pi^{\mathrm{src}}$ without adaptation as the zero-shot baseline.
In simulation, we compare \method{} with demonstration-based and demonstration-free adaptation methods, the two groups discussed in \cref{sec:related_work}.

The demonstration-based methods are FLA~\cite{li2026fla}, RETAIN~\cite{yadav2026retain}, and DART~\cite{kang2026dart}.
Following the protocol of DART, we adapt each of the three methods with the same five target demonstrations, one from each of the five LIBERO scenes, and evaluate the resulting policy on all 40 tasks.
We obtain these demonstrations by replaying five source demonstrations in the target configuration.
DART additionally uses these five source demonstrations to extract its domain update.
The demonstration-free methods are WorldAgen~\cite{worldagen2026}, ILA~\cite{yoneda2022ila}, and MoVie~\cite{yang2023movie}.
Since these methods were developed for other architectures, we implement them on $\pi_{0.5}$ and train them on $\mathcal{D}_{\mathrm{probe}}^{\mathrm{tgt}}$, the same target probing data as \method{}.
ILA additionally uses $\mathcal{D}_{\mathrm{probe}}^{\mathrm{src}}$ during adaptation, as in its original formulation.
We do not compare with in-context methods~\cite{wang2026icwm,zhang2026selfadaptive}, which require training on diverse configurations before deployment and thus cannot use $\pi^{\mathrm{src}}$ as is.

In the real-world experiments, we compare our method with the two state-of-the-art demonstration-based and demonstration-free methods, DART and MoVie, which were the strongest method of each group in simulation.
For DART, we use one source and one target demonstration per task and adapt a single policy for all four tasks.
MoVie is trained on the same $\mathcal{D}_{\mathrm{probe}}^{\mathrm{tgt}}$ as \method{}.

\subsection{Comparison with State-of-the-Art Methods}

\begin{figure}[t!]
\centering
\includegraphics[width=\columnwidth]{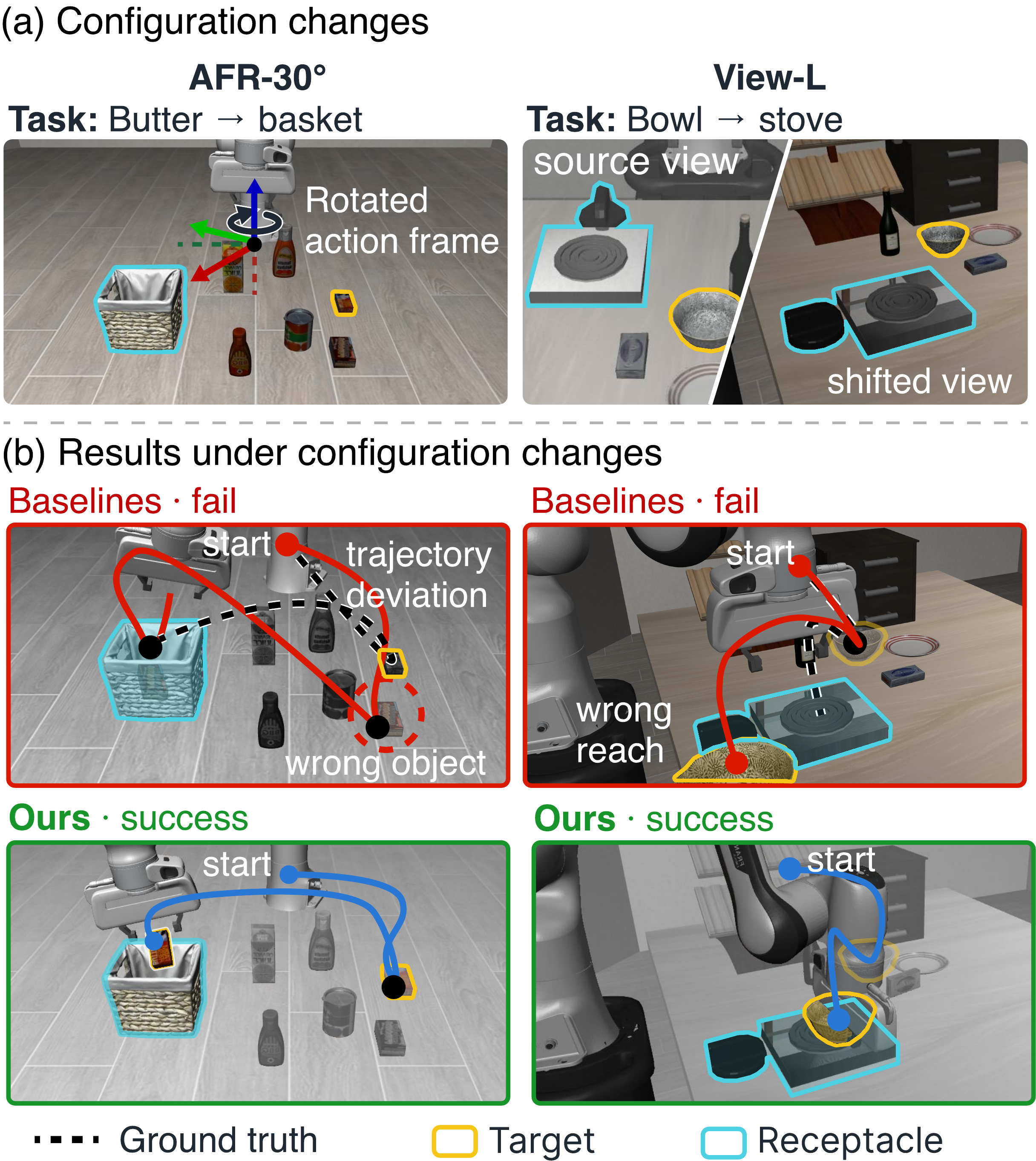}
\caption{
    \textbf{Qualitative results.}
    (a) The $30^{\circ}$ action-frame rotation (AFR-$30^{\circ}$) and the large viewpoint shift (View-L).
    (b) End-effector paths in representative episodes, with the ground-truth path dashed.
    Under the rotation, the baselines turn away from the ground truth and reach the wrong object, and under the viewpoint shift, they reach the wrong location.
    \method{} completes both tasks.
}
\label{fig:qualitative}
\vspace{-1em}
\end{figure}

We compare \method{} with demonstration-based and demonstration-free adaptation methods under six configuration changes in simulation and a composite change in the real world.
\Cref{tab:main,tab:real_world} report the success rates, and \cref{fig:qualitative} shows qualitative example rollouts in simulation.

\paragraph{Simulation experiments.}
\label{sec:main_results}

Without target demonstrations, \method{} improves over the zero-shot policy under all six configuration changes, raising the average success rate from 54.0\% to 87.7\%, above the 76.0\% of DART, the strongest demonstration-based method.
The gap to demonstration-based methods grows with the size of the change.
Under the $30^{\circ}$ action-frame rotation and the large viewpoint shift, \method{} reaches 91.9\% and 73.0\%, whereas the best demonstration-based methods reach 55.7\% (RETAIN) and 61.3\% (DART), respectively.
The other demonstration-free methods, which optimize their self-supervised objectives through a separate prediction branch, help mainly under viewpoint shifts.
MoVie, the strongest of them at 63.6\% on average, gains 49.5pp under the large viewpoint shift but stays within 1.7pp of the zero-shot policy under every action-frame rotation.
We attribute this to their updates reaching the policy only through the features shared with the separate branch, leaving its action expert unchanged.
These methods can even fall below the zero-shot policy, as WorldAgen does under the medium viewpoint shift (59.3\% vs.\ 63.5\%) and the $20^{\circ}$ action-frame rotation (50.4\% vs.\ 53.1\%), likely because updates for their objectives conflict with what the policy relies on.
In contrast, \method{} learns inverse dynamics through the policy itself, including its action expert, and improves under both kinds of change.
Its sharing-guided regularization limits such conflicts, as the ablation in \cref{sec:ablations} shows.

\vspace{-0.75em}\paragraph{Real-world experiments.}
\label{sec:real_world_results}
We next evaluate \method{} on a real robot under a composite viewpoint shift and $30^{\circ}$ action-frame rotation, where the zero-shot policy succeeds in only 54.2\% of trials on average.
With about 10 minutes of target probing data and no target demonstrations, \method{} raises the average success rate to 92.4\%.
It improves every task, by at least 22.2pp and by up to 50.0pp on Stack, showing that adaptation from probing data alone carries over from simulation to a real robot.
DART reaches 65.3\% on average even though it uses a target demonstration of every evaluated task.
\method{} instead uses only probing data, which the robot collects regardless of the task, so the same data can be used for every task in the new configuration.
MoVie stays close to the zero-shot policy at 55.6\%, consistent with its results under action-frame rotations in simulation.

\vspace{-0.75em}\paragraph{Qualitative results.}
To show how the methods differ under each change, \cref{fig:qualitative} visualizes representative examples of the previous methods and \method{} under the $30^{\circ}$ action-frame rotation and the large viewpoint shift.
Under the rotation, the previous methods fail to compensate for the rotated action frame, so their path turns away from the ground truth and reaches the wrong object, whereas \method{} follows the ground truth.
Under the viewpoint shift, the previous methods fail to adapt to the shifted view and reach the wrong location.
In contrast, \method{} successfully reaches the bowl.

\subsection{In-Depth Analysis}
\label{sec:analysis}

\paragraph{Ablation study.}
\label{sec:ablations}
\Cref{tab:ablation_components} ablates the two components of our adaptation, the shared head and sharing-guided regularization, under the large viewpoint shift and the $30^{\circ}$ action-frame rotation.
We freeze the LLM in all settings, since adapting it collapses the policy, as shown in \cref{supp:llm}.
Without the shared head (\#1), IDM is decoded by a separate copy of the action expert, so adaptation changes the policy only through the vision encoder.
This raises success under the large viewpoint shift to 63.4\% but leaves the $30^{\circ}$ rotation close to the zero-shot policy (26.2\% in \#1 vs.\ 21.7\% in `Zero-shot'), since correcting a rotated action frame requires changing the action expert.
Adding regularization (\#2) changes little, raising the average by 1.5pp, as it constrains only the vision encoder, whose largely shared layers are weakly regularized.
Sharing the head (\#3) lets adaptation reach the action expert, raising success under the rotation to 61.8\% but lowering it under the viewpoint shift to 49.4\%, below the 63.4\% of \#1.
Without regularization, IDM updates to the action expert can overwrite task knowledge that IDM does not require, as anticipated in \cref{sec:adaptation}.
Adding sharing-guided regularization (\#4) raises success to 74.0\% under the viewpoint shift and 91.4\% under the rotation, showing that the two components are complementary.

\begin{table}[!t]
\centering
\caption{
    \textbf{Ablation study.}
    Success rates (\%) in LIBERO under the large viewpoint shift (View-L) and the $30^{\circ}$ action-frame rotation (AFR-$30^{\circ}$).
    \emph{Shared head}: IDM is decoded by the policy's own action expert rather than a separate copy, so adaptation also updates the action expert.
    \emph{Reg.}: sharing-guided regularization in \cref{eq:reg}, which applies only to the vision encoder without a shared head.
}
\label{tab:ablation_components}
\small
\setlength{\tabcolsep}{3pt}
\renewcommand{\arraystretch}{1.12}
\begin{tabular*}{\columnwidth}{@{\extracolsep{\fill}}cccccc@{\hspace{5pt}}}
\toprule
\multirow{2}{*}[-0.66ex]{\textbf{\#}}
& \multicolumn{2}{c}{\textbf{Components}}
& \multirow{2}{*}[-0.66ex]{\textbf{View-L}}
& \multirow{2}{*}[-0.66ex]{\textbf{AFR-$\boldsymbol{30^{\circ}}$}}
& \multirow{2}{*}[-0.66ex]{\textbf{Avg.}} \\
\cmidrule(lr){2-3}
& \textbf{Shared head} & \textbf{Reg.\ $\boldsymbol{\mathcal{R}}$} & & & \\
\midrule
& \multicolumn{2}{c}{Zero-shot} & 11.3 & 21.7 & 16.5 \\
\midrule
1 & \xmark & \xmark & 63.4 & 26.2 & 44.8 \\
2 & \xmark & \cmark & 64.3 & 28.4 & 46.3 \\
3 & \cmark & \xmark & 49.4 & 61.8 & 55.6 \\
4 & \cmark & \cmark & \textbf{74.0} & \textbf{91.4} & \textbf{82.7} \\
\bottomrule
\end{tabular*}
\vspace{-0.5em}
\end{table}

\vspace{-0.5em}
\paragraph{Effect of source preparation.}
\label{sec:source_preparation}
Source preparation trains the policy on additional data, the source probing data, before deployment.
To separate the effect of this extra training from that of target adaptation, we evaluate the prepared policy in the target configurations without adapting it.
Averaged over the six configurations, the prepared policy succeeds in 54.4\% of episodes, nearly the same as the 54.1\% of the zero-shot policy.
Adapting the prepared policy with target probing data raises the average to 86.5\%, so nearly all improvement comes from target adaptation.
This indicates that source preparation matters not because it makes the policy more robust to configuration changes, but because it teaches the policy to perform IDM, which allows it to learn from probing data after deployment.
Per-configuration results are provided in \cref{supp:prep_results}.

\begin{table}[!t]
\centering
\caption{
    \textbf{Distribution of the regularization across layers.}
    Success rates (\%) in LIBERO under the large viewpoint shift (View-L) and the $30^{\circ}$ action-frame rotation (AFR-$30^{\circ}$).
    The settings differ only in the layer weight $w_l$ that replaces $1-(s_l)^k$ in \cref{eq:reg}, and the uniform and inverted weights are scaled to match the overall strength of sharing-guided regularization.
}
\label{tab:ablation_layer_weight}
\small
\setlength{\tabcolsep}{2pt}
\renewcommand{\arraystretch}{1.15}
\begin{tabularx}{\columnwidth}{lc*{3}{>{\centering\arraybackslash}X}}
\toprule
\textbf{Regularization} & $\boldsymbol{w_l}$ & \textbf{View-L} & \textbf{AFR-$\boldsymbol{30^{\circ}}$} & \textbf{Avg.} \\
\midrule
None           & $0$           & 49.4 & 61.8 & 55.6 \\
Uniform        & $1$           & 69.1 & 86.1 & 77.6 \\
Inverted       & $s_l^{k}$     & 61.4 & 86.8 & 74.1 \\
Sharing-guided & $1 - s_l^{k}$ & \textbf{74.0} & \textbf{91.4} & \textbf{82.7} \\
\bottomrule
\end{tabularx}
\vspace{-1em}
\end{table}

\vspace{-0.75em}\paragraph{Investigating sharing-guided regularization.}
\label{sec:sharing_analysis}
To see whether it helps to regularize less-shared layers more strongly, as sharing-guided regularization does (\cref{eq:reg}), we fix the overall regularization strength and vary only how it is distributed across layers (\cref{tab:ablation_layer_weight}).
We compare it with uniform regularization, which applies the same strength to all layers, and inverted regularization, which applies the strongest penalty to the most shared layers.
Sharing-guided regularization performs best, exceeding uniform regularization by about 5pp under both the large viewpoint shift and the $30^{\circ}$ action-frame rotation.
Inverted regularization falls below even uniform regularization on average (74.1\% of `Inverted' vs.\ 77.6\% of `Uniform' in Avg.).
Which layers are regularized more strongly therefore matters, not only the overall strength.

\begin{figure}[!t]
\centering
\includegraphics[width=\columnwidth]{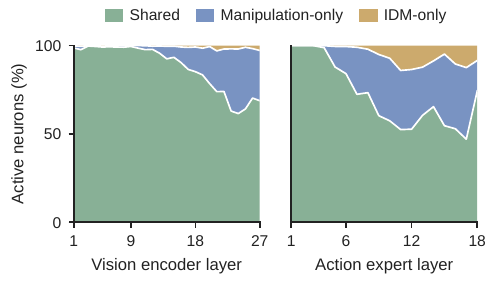}
\vspace{-1em}
\caption{
    \textbf{Neuron sharing between manipulation and IDM.}
    Active MLP neurons in each layer of $\pi^{\mathrm{prep}}$ in LIBERO, with the shared fraction giving the sharing ratio $s_l$.
    The fraction of shared neurons generally decreases in deeper layers, and most of the neurons that are not shared are specific to manipulation.
}
\label{fig:sharing}
\vspace{-1em}
\end{figure}

We next examine which layers our regularization constrains most strongly by plotting the sharing ratio of each layer in $\pi^{\mathrm{prep}}$ (\cref{fig:sharing}).
Both the vision encoder and the action expert share their early layers almost fully, and sharing generally decreases in deeper layers.
These trends match prior findings that early layers learn general features that transfer across tasks, whereas deeper layers become task-specific~\cite{yosinski2014transferable}.
In both modules, most unshared neurons are specific to manipulation rather than to IDM.
This asymmetry is expected, since IDM relies mainly on the observation--action mapping, whereas manipulation also requires knowing what to do in each task.
Sharing-guided regularization may work best because it lets the highly shared layers adapt this mapping while constraining the less-shared layers, where manipulation-specific neurons are concentrated.

\vspace{-0.75em}\paragraph{Scaling the probing budget.}
\label{sec:probing_data_scaling}

\begin{figure}[!t]
\centering
\includegraphics[width=\columnwidth]{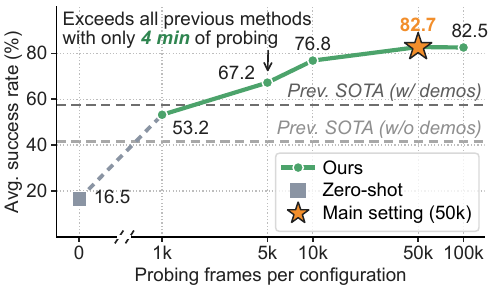}
\vspace{-2em}
\caption{
    \textbf{Scaling the probing budget.}
    Average success rate (\%) in LIBERO over the large viewpoint shift and the $30^{\circ}$ action-frame rotation as the number of source and target probing frames per configuration varies (log scale).
    The point at 0 frames is the zero-shot policy, and the dashed lines mark the best baselines with and without target demonstrations (DART and MoVie).
    Success rises steeply up to 10k frames and saturates at 50k frames, about 42 minutes of probing at 20~Hz.
}
\label{fig:data_budget}
\vspace{-1em}
\end{figure}

Since the robot must collect probing data on its own in each new configuration, we next examine how much of it is needed for adaptation.
To this end, we vary the number of probing frames from 1k to 100k, scaling the source and target probing data together, and report the average success rate over the large viewpoint shift and the $30^{\circ}$ action-frame rotation (\cref{fig:data_budget}).
With only 1k frames, which take less than a minute of probing per configuration, \method{} already outperforms the best baseline without target demonstrations (53.2\% vs.\ 41.5\%).
With 5k frames, about 4 minutes of probing, it also outperforms the best baseline that uses target demonstrations (67.2\% vs.\ 57.5\%).
The success rate continues to rise to 76.8\% at 10k frames and 82.7\% at the 50k frames used in our main experiments, which correspond to about 42 minutes of probing.
Doubling the data to 100k frames brings no further gain (82.5\%), indicating that the benefit saturates around this budget.
Most of the gain from larger budgets comes from the large viewpoint shift, whereas the $30^{\circ}$ action-frame rotation already reaches 91.4\% with 1k frames.

\section{Conclusion}
\label{sec:conclusion}

We presented \method{}, which adapts a VLA policy to a new deployment configuration without target demonstrations, using only task-agnostic probing data that the robot collects on its own.
Since manipulation and inverse dynamics rely on the same observation--action mapping that a configuration change alters, \method{} learns inverse dynamics through the policy itself, including its action expert.
Sharing-guided regularization keeps these updates from overwriting manipulation skills by holding less-shared layers closer to the prepared policy.
\method{} raises the average success rate from 54.0\% to 87.7\% across six configuration changes in LIBERO and from 54.2\% to 92.4\% on a real robot, exceeding demonstration-based adaptation in both settings.

\vspace{-0.75em}\paragraph{Limitations and future work.}
\hspace{-.5em}Our formulation assumes fixed target configurations for VLA adaptation.
Continual learning from the robot's interactions could help track gradual configuration changes.
Our probing collects data while the end effector moves between waypoints, without grasping or contacting objects.
Including these could support studies of adaptation to a wider range of configurations.

{
    \small
    \bibliographystyle{ieeenat_fullname}
    \bibliography{main}
}

\clearpage
\setcounter{dbltopnumber}{4}
\raggedbottom
\maketitlesupplementary
\appendix
\setcounter{table}{0}
\setcounter{figure}{0}
\setcounter{equation}{0}
\renewcommand{\thetable}{S\arabic{table}}
\renewcommand{\thefigure}{S\arabic{figure}}
\renewcommand{\theequation}{S\arabic{equation}}
\renewcommand{\theHequation}{S\arabic{equation}}

\section{Method Details}
\label{supp:impl}

\subsection{IDM Input and Loss}
\label{supp:probe_loss}
From $\mathcal{D}_{\mathrm{probe}}^e$, $e\in\{\mathrm{src},\mathrm{tgt}\}$, we take consecutive $H$-step segments $(o_t^e,A_t^e,o_{t+H}^e)$, where $A_t^e=(a_t^e,\ldots,a_{t+H-1}^e)\in\mathbb{R}^{H\times d}$ are the executed actions and $d$ is the action dimension; $H=10$ in simulation and $H=32$ in the real world.
In simulation, the policy receives the third-person images of $o_t^e$ and $o_{t+H}^e$, and in the real world, it receives the third-person and wrist images of both.
The policy also receives a fixed text prompt $\ell_{\mathrm{IDM}}$ without the task instruction, \textit{Compare the first scene image and the second scene image, then predict a canonical sequence of $H$ robot actions}, with $H$ replaced by its value.

The IDM target is $\bar A_t^e$ in \cref{eq:probe}, the average translational and rotational increment over the segment.
This target is a single action, whereas the base policy predicts a chunk of $H$ actions with flow matching~\cite{intelligence2025pi05}.
We therefore form the chunk $\tilde A_t^e\in\mathbb{R}^{H\times d}$ that repeats $\bar A_t^e$ at every step.
Given noise $\epsilon\in\mathbb{R}^{H\times d}$ and a timestep $\tau$, the policy predicts a velocity $v_\theta$ from $(1-\tau)\tilde A_t^e+\tau\epsilon$, and the target velocity is $\epsilon-\tilde A_t^e$.
We define the loss as
\begin{equation}
\mathcal{L}_{\mathrm{FM}}=\mathbb{E}_{\tau,\epsilon}\Big\|\tfrac{1}{H}\textstyle\sum_{h=1}^{H}\big(v_{\theta,h}-(\epsilon_h-\tilde A_{t,h}^e)\big)\Big\|_2^2.
\label{eq:supp_mean_flow_loss}
\end{equation}
The error is averaged over $H$ steps before squaring, so the loss depends only on the average predicted velocity.
How motion is distributed over the steps is left unconstrained.

\subsection{Source Preparation}
\label{supp:source_prep}

\paragraph{Starting policy.}
In simulation, $\pi^{\mathrm{src}}$ is the released $\pi_{0.5}$-LIBERO checkpoint~\cite{intelligence2025pi05}, trained on LIBERO demonstrations, and in the real world, it is $\pi_{0.5}$ fine-tuned on our source demonstrations with its original objective for 10,000 updates.
Each setting is prepared once, and $\pi^{\mathrm{prep}}$ is the starting point for every target configuration in that setting.

\paragraph{Training.}
Each update sums $\mathcal{L}_{\mathrm{policy}}$ on 32 demonstration samples and $\mathcal{L}_{\mathrm{IDM}}$ on 32 source probing segments with equal weight (\cref{eq:preparation}).
As in training $\pi^{\mathrm{src}}$, we use the LIBERO demonstrations~\cite{liu2023libero} of the four suites, filtered as in OpenVLA~\cite{kim2024openvla}, in simulation and our 96 source demonstrations in the real world.
All parameters, including the language model, are trained for 10,000 updates with a learning rate of $1\times10^{-5}$, kept constant after 100 warmup updates.
\cref{tab:supp_source_prep} lists all settings.

\begin{table}[H]
\centering
\caption{
    \textbf{Source preparation settings.}
}
\label{tab:supp_source_prep}
 \small
\setlength{\tabcolsep}{3pt}
\renewcommand{\arraystretch}{1.12}
\begin{tabular*}{\columnwidth}{@{\extracolsep{\fill}}lcc@{}}
\toprule
\textbf{Settings} & \textbf{Simulation} & \textbf{Real world} \\
\midrule
Source policy & $\pi_{0.5}$-LIBERO & $\pi_{0.5}$ + source FT \\
IDM interval $H$ & 10 & 32 \\
Probing frames & 50{,}000 & 18{,}017 \\
Batch size & \multicolumn{2}{c}{32} \\
Optimizer & \multicolumn{2}{c}{AdamW} \\
Learning rate & \multicolumn{2}{c}{$1\times10^{-5}$} \\
Steps & \multicolumn{2}{c}{10{,}000} \\
\bottomrule
\end{tabular*}
\end{table}

\subsection{Sharing Ratio}
\label{supp:sharing}
We run $\pi^{\mathrm{prep}}$ without backward passes on 4,096 source demonstration samples for manipulation and 4,096 source probing segments for IDM, both at the first denoising step ($\tau=1$).
For each MLP neuron $i$ of layer $l$, $p_{l,i}^{r}$ is the fraction of tokens in run $r\in\{\mathrm{manipulation},\mathrm{IDM}\}$ for which its pre-activation is positive, taken at the gate projection in the action expert and at the first projection in the vision encoder.
A neuron is active if $\max_r p_{l,i}^{r}\ge0.01$ and shared if, in addition, $\max_r p_{l,i}^{r}<2\min_r p_{l,i}^{r}$.
The sharing ratio $s_l$ is the fraction of active neurons that are shared.

\subsection{Target Adaptation}
\label{supp:target}
The weights $1-s_l^k$ in \cref{eq:reg}, with $s_l$ from \cref{supp:sharing}, apply to all parameters of each layer of the vision encoder and the action expert.
The action input and output projections and the timestep MLP are not regularized.
We set $k=10$, with $\lambda=5\times10^{-3}$ for viewpoint shifts and the real-world change, and $\lambda=5\times10^{-2}$ for action-frame rotations.
We freeze the LLM and train the remaining parameters with the IDM loss on batches of 32 target probing segments, for 10,000 updates in simulation and 1,000 in the real world, with a learning rate of $5\times10^{-5}$ kept constant after 500 warmup updates.
At evaluation in simulation, the wrist camera, which IDM does not use, is encoded with the vision encoder of $\pi^{\mathrm{prep}}$.
\cref{tab:supp_target} lists all settings.

\begin{table}[t]
\centering
\caption{
    \textbf{Target adaptation settings.}
}
\label{tab:supp_target}
\small
\renewcommand{\arraystretch}{1.12}
\begin{tabularx}{\columnwidth}{@{}X*{3}{>{\centering\arraybackslash}p{1.55cm}}@{}}
\toprule
\multirow{2}{*}[-0.4ex]{\textbf{Settings}} & \multicolumn{2}{c}{\textbf{Simulation}} & \multirow{2}{*}[-0.4ex]{\textbf{Real world}} \\
\cmidrule(lr){2-3}
 & \textbf{AFR} & \textbf{View} & \\
\midrule

$\lambda$ & $5\times10^{-2}$ & $5\times10^{-3}$ & $5\times10^{-3}$ \\
$k$ & 10 & 10 & 10 \\
IDM interval $H$ & 10 & 10 & 32 \\
Probing frames & 50{,}000 & 50{,}000 & 18{,}035 \\
Batch (probe) & \multicolumn{3}{c}{32} \\
Optimizer & \multicolumn{3}{c}{AdamW} \\
Learning rate & \multicolumn{3}{c}{$5\times10^{-5}$} \\
Steps & 10{,}000 & 10{,}000 & 1{,}000 \\
\bottomrule
\end{tabularx}
\end{table}

\section{Baseline Details}
\label{supp:baselines}
All baselines start from the same $\pi^{\mathrm{src}}$ as \method{} in each setting (\cref{supp:source_prep}), and for each target configuration, each method adapts a single policy to perform all tasks.
WorldAgen, ILA, and MoVie require a source-side stage, which replaces our IDM loss in source preparation with each method's own objective.
\subsection{Simulation}
\label{supp:baselines_sim}
FLA, RETAIN, and DART adapt with the five target demonstrations, and WorldAgen, ILA, and MoVie adapt with the same target probing data as \method{}.
We selected the hyperparameters of WorldAgen, ILA, and MoVie using target success rates, so these baseline numbers are optimistic.

\paragraph{FLA.}
FLA~\cite{li2026fla} adapts the vision encoder with low-rank adapters.
Since its code is not released, we attach rank-16 LoRA~\cite{hu2022lora} with $\alpha=16$ to both MLP projections of every vision-encoder block and freeze all other parameters, which gives 4.7M trainable parameters.
Following the paper's appendix, we train the adapters with the imitation loss on the five target demonstrations for 1,500 updates.

\paragraph{RETAIN.}
RETAIN~\cite{yadav2026retain} interpolates between the parameters of the source and fine-tuned policies.
As in DART~\cite{kang2026dart}, we fine-tune all parameters of $\pi^{\mathrm{src}}$ on the five target demonstrations for 1,000 updates.
We then merge all parameters as $(1-\alpha)\theta^{\mathrm{src}}+\alpha\theta^{\mathrm{ft}}$ with $\alpha=0.5$, the value in the official implementation.

\paragraph{DART.}
DART~\cite{kang2026dart} extracts a domain update from one-shot fine-tuning on paired source and target demonstrations and adds it to the policy.
For viewpoint shifts, we use the checkpoints released by the authors, which are adapted from the same five demonstrations.
For action-frame rotations, we fine-tune $\pi^{\mathrm{src}}$ separately on the five source demonstrations and on their replays in the target configuration for 5,000 updates each, and merge the two with the official code using a scaling coefficient of 0.8 on all parameters.

\paragraph{WorldAgen.}
WorldAgen~\cite{worldagen2026} predicts future observations through the policy backbone and adapts the backbone with this prediction loss alone.
As in the paper, the VLM processes the current third-person image tokens, the state, and the next three actions with learned query tokens, and a small transformer decoder predicts the third-person image three steps ahead.
In the source stage, this image loss is added to the policy loss with weight 0.1, for 10,000 updates on the same data as our source preparation.
During adaptation, LoRA~\cite{hu2022lora} adapters on the VLM and the full vision encoder are trained with the image loss for 2,000 updates, while the action expert stays fixed.

\paragraph{ILA.}
ILA~\cite{yoneda2022ila} aligns target latents to a buffer of source latents with a Wasserstein critic and keeps them consistent with inverse and forward dynamics models trained in the source.
In the source stage, $\pi^{\mathrm{src}}$ is trained with an auxiliary inverse dynamics head on the third-person image tokens for 10,000 updates on the same data as our source preparation.
The latent is the mean of these tokens, and a forward model is trained on the latents of the source probing data, which also form the source buffer.
During adaptation, only the vision encoder is trained for 10,000 updates, with the critic and dynamics updates of the official code.

\paragraph{MoVie.}
MoVie~\cite{yang2023movie} freezes a latent dynamics model and adapts spatial transformers (STNs)~\cite{jaderberg2015stn} in the encoder so that target transitions agree with it.
In the source stage, a transformer learns to predict the third-person image tokens 10 steps ahead from the current tokens and the executed actions, for 10,000 updates on the same data as our source preparation.
During adaptation, two STNs are trained, one on the input image and one after the patch embedding.
As in the paper, the vision encoder is also updated for viewpoint shifts.
Under action-frame rotations, updating it collapsed the policy to 0\% success, so we keep it fixed.

\begin{figure*}[t]
\centering
\includegraphics[width=\textwidth]{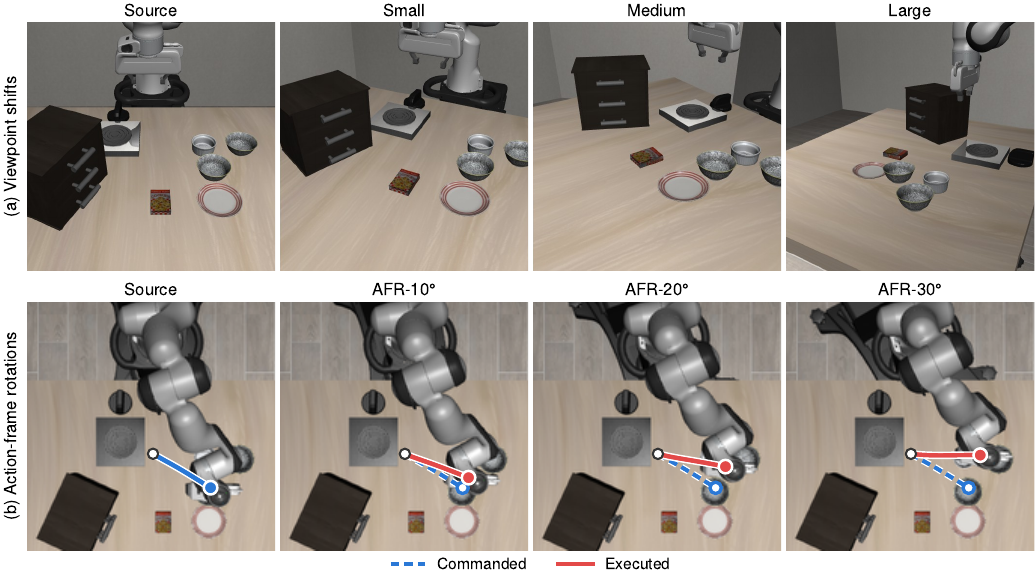}
\caption{\textbf{LIBERO configuration changes.}
(a) Third-person camera images in the source configuration and under the small, medium, and large viewpoint shifts for the first task of LIBERO-Spatial.
(b) The same straight motion command executed in the source configuration and under action-frame rotations of $10^{\circ}$, $20^{\circ}$, and $30^{\circ}$.
The dashed line is the commanded path and the solid line is the executed path.}
\label{fig:supp_libero_changes}
\end{figure*}

\subsection{Real World}
\label{supp:baselines_real}

\paragraph{DART.}
DART uses five pairs of source and target demonstrations, one for each task instruction (Hang has one per branch), and merges the resulting fine-tunes into a single policy.
Unlike the original protocol, every evaluated task thus has a target demonstration.
The source and target sets are each fine-tuned for 1,000 updates, with all other settings identical to simulation.

\paragraph{MoVie.}
The source stage runs for 5,000 updates, with the dynamics model predicting 32 steps (about 1~s) ahead.
Adaptation runs for 5,000 updates.

\section{Experimental Setup}
\label{supp:setup}

\subsection{Simulation}
\label{supp:libero}

\paragraph{Configuration changes.}
The viewpoint shifts use the camera poses of DART~\cite{kang2026dart} (\cref{fig:supp_libero_changes}a).
The small, medium, and large shifts move the third-person camera from its source pose by $(0, 0.3, -0.1)$, $(-0.2, 0.7, -0.2)$, and $(-1.2, 1.0, -0.2)$~m in the world frame and turn it to keep the workspace in view.
The wrist camera is unchanged.
An action-frame rotation by $\theta$ rotates both the translational and rotational components of every output action about the vertical axis by $\theta$ before execution, leaving both cameras unchanged (\cref{fig:supp_libero_changes}b).

\begin{figure}[t]
\centering
\includegraphics[width=0.7\columnwidth]{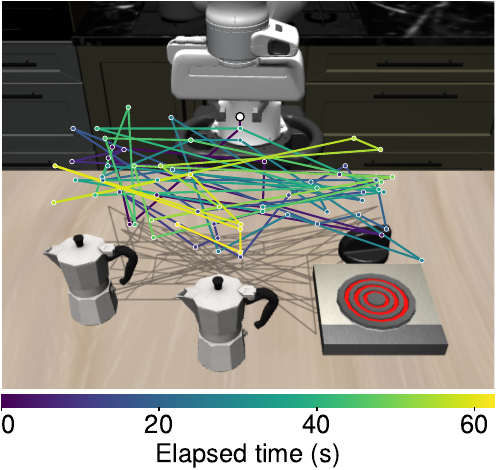}
\caption{\textbf{Probing data in simulation.}
Planned end-effector path over the 1,250 source probing steps of a LIBERO-10 task, projected onto the third-person image and colored by time.
Dots mark the waypoints, and the white dot marks the initial position.
Gray lines on the table are the vertical projection of the path.}
\label{fig:supp_probing}
\end{figure}

\paragraph{Probing data.}
\label{supp:probing}
Waypoints are sampled uniformly from the points on a 4~cm grid around the initial end-effector position that the robot can reach while staying at least 4~cm from objects, and this set is the same in all configurations of a task.
The end effector follows the shortest collision-free path to each waypoint (\cref{fig:supp_probing}).
We record 1,250 steps per task at 20~Hz, giving 50,000 frames (about 42 minutes) per configuration.

\paragraph{Evaluation protocol.}
Each of the 40 tasks runs from its 50 predefined initial states, giving 2,000 episodes per evaluation seed.
The main comparison uses seeds 7, 17, and 27, and analyses use seed 7.
The policy receives third-person and wrist camera images, rendered at $256\times256$ and resized to $224\times224$, with the task instruction.
After 10 no-op steps to settle objects, the policy executes the first 5 actions of each predicted chunk.
An episode succeeds if the task's goal conditions hold within 220, 280, 300, and 520 steps for Spatial, Object, Goal, and LIBERO-10, respectively.

\subsection{Real World}
\label{supp:real}

\begin{figure*}[t]
\centering
\includegraphics[width=0.9\textwidth]{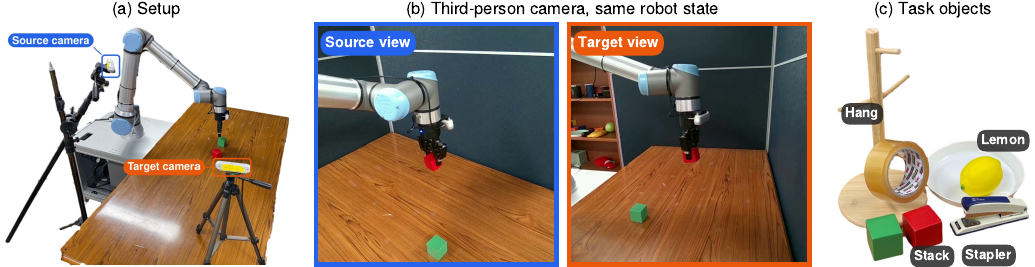}
\caption{\textbf{Real-world setup.}
(a) UR10e arm with the third-person camera in the source and target configurations.
(b) Third-person images from the two configurations at the same robot state, from a Stack demonstration and its replay in the target configuration.
(c) Objects of the four tasks.}
\label{fig:supp_real_setup}
\end{figure*}

\paragraph{Hardware setup.}
We use a UR10e arm with a Robotiq 2F-85 gripper and two Intel RealSense D455 cameras, one third-person and one on the wrist (\cref{fig:supp_real_setup}).

\paragraph{Configuration change.}
In the source configuration, the third-person camera is mounted on a stand beside the robot base.
In the target configuration, it stands on a tripod on the far side of the table, facing the robot (\cref{fig:supp_real_setup}).
The controller also rotates only the translational component of each output action by $30^{\circ}$ about the robot base's vertical axis before execution.

\paragraph{Probing data.}
With the objects removed, waypoints are sampled uniformly from a box of about $37\times42\times33$~cm in which the end effector stays reachable and visible to the third-person camera.
The end effector moves between them along straight lines at 10~cm/s.
We record 10 minutes per configuration at 30~Hz, giving 18,017 source and 18,035 target frames.

\paragraph{Source demonstrations.}
Hang has two instructions, one for each branch of the stand, so the four tasks have five instructions in total.
We collect 24 source demonstrations per task, 96 in total, and for Hang, 12 use the top branch and 12 the bottom branch.

\paragraph{Evaluation protocol.}
Each task is evaluated over 36 trials.
At 30~Hz, the policy receives both $1280\times720$ camera images, center-cropped and resized to $224\times224$, the six joint angles, and the task instruction.
It outputs chunks of 32 actions, each consisting of end-effector translation and rotation increments and a binary gripper command.
Stack, with the instruction \textit{stack the red cube on the green cube}, succeeds if the red cube rests on the green cube after release.
Stapler, with the instruction \textit{press the stapler}, succeeds if the stapler is pressed closed.
Lemon, with the instruction \textit{put the lemon on the plate}, succeeds if the lemon rests on the plate.
Hang, with the instruction \textit{hang the tape on the top/bottom branch of the stand}, succeeds if the tape hangs on the instructed branch.
Hang is evaluated 18 times for each branch.

\section{Compute}
\label{supp:compute}
On a single NVIDIA B200 GPU, target adaptation takes about 75 minutes for 10,000 updates in simulation and about 8 minutes for 1,000 updates in the real world.
Source preparation and sharing-ratio measurement run once per setting and take about 3 hours and about 10 minutes, respectively.

\section{Additional Analyses}
\label{supp:analyses}

\subsection{Adapting the Language Model}
\label{supp:llm}
Our target adaptation keeps the LLM frozen.
In \cref{tab:supp_llm}, we also adapt the LLM layers, with other settings as in \cref{tab:ablation_components}.
Without regularization, adapting the LLM collapses the policy under both changes with either head, to at most 0.1\% success.
With sharing-guided regularization extended to the LLM layers, the shared head reaches 90.8\% under AFR-$30^{\circ}$ but stays at 0.0\% under View-L, and the separate head reaches 18.9\% under View-L, far below the 64.3\% with the LLM frozen.
Freezing the LLM avoids this collapse.

\begin{table}[H]
\centering
\caption{
    \textbf{Adapting the LLM.}
    Success rates (\%) under View-L and AFR-$30^{\circ}$ after 10,000 updates, 2,000 episodes with a single evaluation seed.
    \emph{Shared head}: IDM is decoded by the policy's own action expert rather than a separate copy, as in \cref{tab:ablation_components}.
    \emph{Reg.}: sharing-guided regularization in \cref{eq:reg}.
    The last row is our method.
}
\label{tab:supp_llm}
\small
\setlength{\tabcolsep}{3pt}
\renewcommand{\arraystretch}{1.12}
\begin{tabular*}{\columnwidth}{@{\extracolsep{\fill}}cccccc@{\hspace{5pt}}}
\toprule
\multicolumn{3}{c}{\textbf{Components}}
& \multirow{2}{*}[-0.66ex]{\textbf{View-L}}
& \multirow{2}{*}[-0.66ex]{\textbf{AFR-$\boldsymbol{30^{\circ}}$}}
& \multirow{2}{*}[-0.66ex]{\textbf{Avg.}} \\
\cmidrule(lr){1-3}
\textbf{LLM} & \textbf{Shared head} & \textbf{Reg.\ $\boldsymbol{\mathcal{R}}$} & & & \\
\midrule
Adapted & \xmark & \xmark & 0.1 & 0.0 & 0.1 \\
Adapted & \xmark & \cmark & 18.9 & 28.1 & 23.5 \\
Adapted & \cmark & \xmark & 0.0 & 0.0 & 0.0 \\
Adapted & \cmark & \cmark & 0.0 & 90.8 & 45.4 \\
\midrule
Frozen  & \xmark & \xmark & 63.4 & 26.2 & 44.8 \\
Frozen  & \xmark & \cmark & 64.3 & 28.4 & 46.3 \\
Frozen  & \cmark & \xmark & 49.4 & 61.8 & 55.6 \\
Frozen  & \cmark & \cmark & \textbf{74.0} & \textbf{91.4} & \textbf{82.7} \\
\bottomrule
\end{tabular*}
\end{table}

\subsection{Effect of Source Preparation}
\label{supp:prep_results}
In \cref{tab:supp_prep_results}, we evaluate the prepared policy in each target configuration without target adaptation, together with the zero-shot policy and our adapted policy.
Preparation alone changes success by less than 6pp in five configurations and lowers it by 9.3pp under View-M, so target adaptation provides nearly all of the gain.

\begin{table}[H]
\centering
\caption{
    \textbf{Effect of source preparation.}
    Success rates (\%) in the six target configurations, 2,000 episodes each with a single evaluation seed.
    \emph{Prepared} is the policy after source preparation without target adaptation.
}
\label{tab:supp_prep_results}
\small
\setlength{\tabcolsep}{3pt}
\renewcommand{\arraystretch}{1.12}
\begin{tabular*}{\columnwidth}{@{\extracolsep{\fill}}lccccccc@{}}
\toprule
\multirow{2}{*}[-0.66ex]{\textbf{Policy}} & \multicolumn{3}{c}{\textbf{AFR}} & \multicolumn{3}{c}{\textbf{View}} & \multirow{2}{*}[-0.66ex]{\textbf{Avg.}} \\
\cmidrule(lr){2-4}\cmidrule(lr){5-7}
 & $\boldsymbol{10^{\circ}}$ & $\boldsymbol{20^{\circ}}$ & $\boldsymbol{30^{\circ}}$ & \textbf{S} & \textbf{M} & \textbf{L} & \\
\midrule
Zero-shot & 86.8 & 52.6 & 21.7 & 88.3 & 63.9 & 11.3 & 54.1 \\
Prepared  & 87.3 & 57.5 & 27.6 & \textbf{90.3} & 54.6 & 9.3  & 54.4 \\
Ours      & \textbf{93.8} & \textbf{93.7} & \textbf{91.4} & 89.1 & \textbf{77.0} & \textbf{74.0} & \textbf{86.5} \\
\bottomrule
\end{tabular*}
\end{table}

\section{IDM Design Choices}
\label{supp:idm_design}

\subsection{IDM Supervision Target}
\label{supp:idm_target}
Our IDM uses the horizon average $\bar A_t^e$ as its target (\cref{supp:probe_loss}).
In \cref{tab:supp_idm_target}, we instead use every recorded action in the segment as the target, with the mean of per-step squared errors and a prompt that asks for the ordered sequence of $H$ actions, in both source preparation and target adaptation.
This lowers View-L by 4.2pp and raises AFR-$30^{\circ}$ by 2.2pp, so averaging gives the higher mean.

\begin{table}[h]
\centering
\caption{
    \textbf{IDM supervision target.}
    Success rates (\%) after 10,000 updates, 2,000 episodes with a single evaluation seed.
    All other settings follow our method.
}
\label{tab:supp_idm_target}
\small
\setlength{\tabcolsep}{3pt}
\renewcommand{\arraystretch}{1.12}
\begin{tabular*}{\columnwidth}{@{\extracolsep{\fill}}lccc@{}}
\toprule
\textbf{IDM target} & \textbf{View-L} & \textbf{AFR-$\boldsymbol{30^{\circ}}$} & \textbf{Avg.} \\
\midrule
Recorded actions       & 69.8 & \textbf{93.6} & 81.7 \\
Horizon average (ours) & \textbf{74.0} & 91.4 & \textbf{82.7} \\
\bottomrule
\end{tabular*}
\end{table}

\subsection{IDM over Shorter Intervals}
\label{supp:idm_interval}
Our default IDM infers a single average action from two observations $H=10$ steps apart.
In \cref{tab:supp_idm_interval}, we vary this temporal granularity by providing $H/g + 1$ observations sampled every $g$ steps within the same $H$-step segment.
The model is then supervised with the average action of each $g$-step interval during both source preparation and target adaptation.
At $g=1$, the IDM takes all 11 observations at once and predicts every per-step action.

View-L success rates are lower with shorter intervals in this run, most clearly at $g=2$ and $g=1$.
In contrast, AFR-$30^{\circ}$ remains stable across all choices of $g$, varying by at most 2.4pp.
Meanwhile, encoding more observations per segment (from 2 at $g=10$ to 11 at $g=1$) raises target adaptation time from 2.2~h to 16.6~h on a single NVIDIA H100 GPU.
Because $g=5$ takes 1.5$\times$ longer than $g=10$ without a clear gain, we use $g=H$ to minimize both visual input length and adaptation cost.

\begin{table}[h]
\centering
\caption{
    \textbf{IDM over shorter intervals.}
    Success rates (\%) after 10,000 updates, 2,000 episodes with a single evaluation seed and one adaptation run, using the same training seed for all rows.
    \emph{Obs.}: observations per segment.
    \emph{Time}: target adaptation time on one NVIDIA H100 GPU.
    All other settings follow our method.
}
\label{tab:supp_idm_interval}
\small
\setlength{\tabcolsep}{6pt}
\renewcommand{\arraystretch}{1.12}
\begin{tabularx}{\columnwidth}{Xccccc}
\toprule
\textbf{Interval $\boldsymbol{g}$} & \textbf{Obs.} & \textbf{Time} & \textbf{View-L} & \textbf{AFR-$\boldsymbol{30^{\circ}}$} & \textbf{Avg.} \\
\midrule
1         & 11 & 16.6~h & 51.0 & \textbf{92.6} & 71.8 \\
2         & 6  & 7.3~h & 59.4 & 92.3 & 75.9 \\
5         & 3  & 3.3~h & 69.2 & 90.2 & 79.7 \\
\rowcolor{gray!10} 10 (ours) & 2 & 2.2~h & \textbf{74.0} & 91.4 & \textbf{82.7} \\
\bottomrule
\end{tabularx}
\end{table}

\subsection{Weight of the IDM Loss}
\label{supp:idm_weight}
Source preparation sums $\mathcal{L}_{\mathrm{policy}}$ and $\mathcal{L}_{\mathrm{IDM}}$ with equal weight (\cref{eq:preparation}).
To examine whether this balance needs tuning, we multiply $\mathcal{L}_{\mathrm{IDM}}$ by a weight $\beta$ in source preparation (\cref{tab:supp_idm_weight}).

The untuned equal weight $\beta=1$ gives the highest average in this run.
At the other weights from 0.5 to 4, View-L is lower by 6.3 to 11.3pp relative to $\beta=1$, while AFR-$30^{\circ}$ stays within 1.0pp of $\beta=1$.
Only $\beta=0.25$ lowers both, by 29.5pp on View-L and 2.0pp on AFR-$30^{\circ}$, indicating that the IDM loss should not be weighted too lightly.
Across all $\beta$, the source success rate stays between 96.9\% and 97.1\% (close to the 96.9\% of $\pi^{\mathrm{src}}$), so none of these weights degrades task performance in the source configuration.
We therefore keep the two losses at equal weight without introducing an additional hyperparameter.

\begin{table}[H]
\centering
\caption{
    \textbf{Weight of the IDM loss.}
    Success rates (\%) after 10,000 updates, 2,000 episodes with a single evaluation seed and one adaptation run, using the same training seed for all rows.
    \emph{Source}: prepared policy in the source configuration.
    \emph{Avg.}: average of View-L and AFR-$30^{\circ}$.
    All other settings follow our method.
}
\label{tab:supp_idm_weight}
\small
\setlength{\tabcolsep}{6pt}
\renewcommand{\arraystretch}{1.12}
\begin{tabularx}{\columnwidth}{Xcccc}
\toprule
\textbf{Weight $\boldsymbol{\beta}$} & \textbf{Source} & \textbf{View-L} & \textbf{AFR-$\boldsymbol{30^{\circ}}$} & \textbf{Avg.} \\
\midrule
0.25     & 96.9 & 44.5 & 89.4 & 67.0 \\
0.5      & 97.0 & 67.7 & 91.5 & 79.6 \\
\rowcolor{gray!10} 1 (ours) & 97.0 & \textbf{74.0} & 91.4 & \textbf{82.7} \\
2        & \textbf{97.1} & 65.1 & \textbf{92.4} & 78.7 \\
4        & 97.0 & 62.7 & 92.0 & 77.3 \\
\bottomrule
\end{tabularx}
\end{table}

\onecolumn
\section{Per-Suite Results}
\label{supp:results}
\label{supp:full_results}
\cref{tab:supp_full_afr,tab:supp_full_view} break down the success rates of \cref{tab:main} by LIBERO suite.

\begin{table}[h!]
\centering
\caption{
    \textbf{Per-suite results under action-frame rotations.}
    Success rates (\%) in each LIBERO suite, with 500 episodes per suite and seed, averaged over three evaluation seeds with the standard deviation as a subscript.
    For each shift, Avg.\ is the mean across the four suites (40 tasks), matching the corresponding Action-frame rotation column in \cref{tab:main}.
    The first row is $\pi^{\mathrm{src}}$ in the source configuration, as reported in the openpi repository at \url{https://github.com/Physical-Intelligence/openpi}.
}
\label{tab:supp_full_afr}
\small
\setlength{\tabcolsep}{4pt}
\renewcommand{\arraystretch}{1.05}
\begin{tabularx}{\textwidth}{>{\raggedright\arraybackslash}p{2.6cm}*{5}{>{\centering\arraybackslash}X}}
\toprule
\textbf{Method} & \textbf{Spatial} & \textbf{Object} & \textbf{Goal} & \textbf{LIBERO-10} & \textbf{Avg.} \\
\midrule
\multicolumn{6}{l}{\textit{Source configuration (reference)}} \\
$\pi^{\mathrm{src}}$ & 98.8 & 98.2 & 98.0 & 92.4 & 96.9 \\
\midrule
\multicolumn{6}{l}{\textit{Action-frame rotation $10^{\circ}$}} \\
Zero-shot & 92.9\std{1.1} & 88.2\std{1.2} & 91.3\std{1.4} & 71.5\std{1.8} & 86.0\std{0.7} \\
FLA~\cite{li2026fla} & 93.1\std{1.2} & 93.9\std{0.5} & 88.7\std{0.6} & 79.6\std{0.2} & 88.8\std{0.3} \\
RETAIN~\cite{yadav2026retain} & 93.9\std{0.5} & 94.7\std{0.3} & 93.3\std{1.4} & 74.6\std{1.4} & 89.1\std{0.4} \\
DART~\cite{kang2026dart} & 95.1\std{0.2} & 95.6\std{0.5} & 93.4\std{0.9} & 82.9\std{0.5} & 91.8\std{0.1} \\
WorldAgen~\cite{worldagen2026} & 94.3\std{0.8} & 87.5\std{1.6} & 92.8\std{1.2} & 68.8\std{1.1} & 85.8\std{0.7} \\
ILA~\cite{yoneda2022ila} & 94.9\std{0.2} & 84.4\std{0.3} & 94.3\std{0.9} & 71.3\std{2.2} & 86.2\std{0.4} \\
MoVie~\cite{yang2023movie} & 94.0\std{0.7} & 85.9\std{1.9} & 90.7\std{0.8} & 72.6\std{0.3} & 85.8\std{0.5} \\
\rowcolor{gray!12} \textbf{\method{} (Ours)} & \textbf{96.5}\std{0.6} & \textbf{96.8}\std{0.9} & \textbf{97.3}\std{0.2} & \textbf{89.5}\std{1.5} & \textbf{95.0}\std{0.3} \\
\midrule
\multicolumn{6}{l}{\textit{Action-frame rotation $20^{\circ}$}} \\
Zero-shot & 72.1\std{1.9} & 43.7\std{2.1} & 67.7\std{1.6} & 28.9\std{1.7} & 53.1\std{0.6} \\
FLA~\cite{li2026fla} & 74.2\std{0.2} & 75.2\std{1.2} & 60.8\std{3.5} & 47.9\std{0.8} & 64.5\std{1.0} \\
RETAIN~\cite{yadav2026retain} & 85.0\std{0.9} & 84.9\std{1.9} & 73.7\std{1.9} & 58.9\std{2.6} & 75.6\std{0.9} \\
DART~\cite{kang2026dart} & 88.9\std{1.5} & 76.7\std{3.4} & 78.3\std{1.6} & 64.8\std{1.2} & 77.2\std{1.0} \\
WorldAgen~\cite{worldagen2026} & 65.4\std{1.4} & 40.5\std{1.6} & 66.0\std{1.4} & 29.5\std{1.1} & 50.4\std{0.9} \\
ILA~\cite{yoneda2022ila} & 72.4\std{1.1} & 43.0\std{0.6} & 68.0\std{2.3} & 31.9\std{2.4} & 53.8\std{0.6} \\
MoVie~\cite{yang2023movie} & 71.3\std{0.9} & 37.9\std{1.7} & 67.5\std{1.2} & 28.8\std{0.7} & 51.4\std{0.2} \\
\rowcolor{gray!12} \textbf{\method{} (Ours)} & \textbf{96.4}\std{0.9} & \textbf{95.7}\std{1.0} & \textbf{95.3}\std{0.8} & \textbf{87.0}\std{0.5} & \textbf{93.6}\std{0.4} \\
\midrule
\multicolumn{6}{l}{\textit{Action-frame rotation $30^{\circ}$}} \\
Zero-shot & 37.7\std{1.4} & 7.6\std{0.6} & 34.7\std{1.7} & 5.1\std{0.6} & 21.3\std{0.5} \\
FLA~\cite{li2026fla} & 43.3\std{1.6} & 26.1\std{0.8} & 26.1\std{1.4} & 24.9\std{1.6} & 30.1\std{0.6} \\
RETAIN~\cite{yadav2026retain} & 60.5\std{0.3} & 58.1\std{1.6} & 60.9\std{1.7} & 43.1\std{1.5} & 55.7\std{0.6} \\
DART~\cite{kang2026dart} & 76.5\std{1.9} & 46.0\std{0.8} & 53.3\std{1.4} & 39.0\std{1.0} & 53.7\std{0.5} \\
WorldAgen~\cite{worldagen2026} & 36.5\std{2.0} & 4.4\std{0.8} & 37.5\std{2.4} & 5.2\std{0.7} & 20.9\std{1.1} \\
ILA~\cite{yoneda2022ila} & 39.4\std{1.2} & 8.0\std{0.9} & 37.7\std{0.5} & 3.7\std{0.3} & 22.2\std{0.4} \\
MoVie~\cite{yang2023movie} & 39.5\std{0.5} & 5.3\std{0.2} & 38.3\std{2.4} & 3.9\std{0.7} & 21.8\std{0.8} \\
\rowcolor{gray!12} \textbf{\method{} (Ours)} & \textbf{97.0}\std{0.5} & \textbf{92.4}\std{0.7} & \textbf{95.5}\std{1.2} & \textbf{82.7}\std{1.8} & \textbf{91.9}\std{0.6} \\
\bottomrule
\end{tabularx}
\end{table}

\begin{table*}[p]
\centering
\caption{
    \textbf{Per-suite results under viewpoint shifts.}
    Success rates (\%) in each LIBERO suite, with 500 episodes per suite and seed, averaged over three evaluation seeds with the standard deviation as a subscript.
    For each shift, Avg.\ is the mean across the four suites (40 tasks), matching the corresponding Viewpoint shift column in \cref{tab:main}.
    The first row is $\pi^{\mathrm{src}}$ in the source configuration, as reported in the openpi repository at \url{https://github.com/Physical-Intelligence/openpi}.
}
\label{tab:supp_full_view}
\small
\setlength{\tabcolsep}{4pt}
\renewcommand{\arraystretch}{1.05}
\begin{tabularx}{\textwidth}{>{\raggedright\arraybackslash}p{2.6cm}*{5}{>{\centering\arraybackslash}X}}
\toprule
\textbf{Method} & \textbf{Spatial} & \textbf{Object} & \textbf{Goal} & \textbf{LIBERO-10} & \textbf{Avg.} \\
\midrule
\multicolumn{6}{l}{\textit{Source configuration (reference)}} \\
$\pi^{\mathrm{src}}$ & 98.8 & 98.2 & 98.0 & 92.4 & 96.9 \\
\midrule
\multicolumn{6}{l}{\textit{Viewpoint shift Small}} \\
Zero-shot & 91.8\std{1.6} & 95.1\std{0.8} & \textbf{85.6}\std{1.4} & 80.9\std{0.2} & 88.4\std{0.1} \\
FLA~\cite{li2026fla} & 97.0\std{0.2} & \textbf{97.2}\std{1.2} & 81.9\std{0.3} & 86.8\std{1.2} & 90.7\std{0.6} \\
RETAIN~\cite{yadav2026retain} & 95.1\std{0.4} & 76.1\std{1.6} & 73.4\std{1.6} & 71.7\std{1.3} & 79.1\std{0.9} \\
DART~\cite{kang2026dart} & 97.7\std{0.1} & 97.1\std{0.4} & 83.5\std{0.4} & \textbf{86.9}\std{1.7} & 91.3\std{0.5} \\
WorldAgen~\cite{worldagen2026} & 97.1\std{0.2} & 95.3\std{0.9} & 79.3\std{0.6} & 85.6\std{1.8} & 89.3\std{0.5} \\
ILA~\cite{yoneda2022ila} & 95.7\std{0.8} & 97.1\std{1.4} & 82.6\std{1.1} & 83.3\std{0.7} & 89.7\std{0.5} \\
MoVie~\cite{yang2023movie} & 97.3\std{0.9} & 96.1\std{0.3} & 83.1\std{0.9} & 79.3\std{0.2} & 89.0\std{0.4} \\
\rowcolor{gray!12} \textbf{\method{} (Ours)} & \textbf{98.6}\std{0.5} & 96.3\std{0.2} & 85.3\std{1.2} & 85.2\std{1.1} & \textbf{91.4}\std{0.1} \\
\midrule
\multicolumn{6}{l}{\textit{Viewpoint shift Medium}} \\
Zero-shot & 65.1\std{0.8} & 86.1\std{1.9} & 69.8\std{0.6} & 33.1\std{0.4} & 63.5\std{0.5} \\
FLA~\cite{li2026fla} & 83.9\std{0.3} & 92.0\std{1.2} & 64.9\std{0.9} & 53.3\std{1.9} & 73.5\std{0.5} \\
RETAIN~\cite{yadav2026retain} & 74.7\std{0.7} & 77.6\std{1.0} & 50.7\std{1.3} & 52.9\std{2.4} & 64.0\std{0.3} \\
DART~\cite{kang2026dart} & 84.9\std{1.0} & \textbf{97.1}\std{0.6} & 73.6\std{0.7} & \textbf{68.2}\std{0.9} & 80.9\std{0.7} \\
WorldAgen~\cite{worldagen2026} & 67.5\std{0.7} & 82.9\std{0.1} & 51.7\std{0.8} & 35.1\std{1.0} & 59.3\std{0.1} \\
ILA~\cite{yoneda2022ila} & 75.2\std{2.7} & 90.4\std{0.7} & 70.5\std{1.6} & 30.5\std{1.6} & 66.7\std{1.2} \\
MoVie~\cite{yang2023movie} & 81.7\std{1.2} & 92.5\std{0.6} & 73.9\std{0.8} & 41.8\std{1.3} & 72.5\std{0.2} \\
\rowcolor{gray!12} \textbf{\method{} (Ours)} & \textbf{91.3}\std{0.2} & 95.5\std{0.6} & \textbf{78.8}\std{0.9} & 59.3\std{1.0} & \textbf{81.2}\std{0.1} \\
\midrule
\multicolumn{6}{l}{\textit{Viewpoint shift Large}} \\
Zero-shot & 10.9\std{1.5} & 0.2\std{0.0} & 29.6\std{2.3} & 6.1\std{0.7} & 11.7\std{0.4} \\
FLA~\cite{li2026fla} & 59.1\std{1.2} & 47.4\std{2.2} & 40.9\std{0.5} & 43.1\std{0.5} & 47.6\std{0.6} \\
RETAIN~\cite{yadav2026retain} & 49.3\std{1.9} & 62.9\std{0.1} & 34.1\std{1.4} & 25.3\std{1.1} & 42.9\std{0.6} \\
DART~\cite{kang2026dart} & 66.3\std{0.6} & 79.5\std{1.3} & 48.5\std{1.4} & \textbf{50.7}\std{0.1} & 61.3\std{0.6} \\
WorldAgen~\cite{worldagen2026} & 32.5\std{1.0} & 0.5\std{0.3} & 44.7\std{1.1} & 4.5\std{0.9} & 20.6\std{0.2} \\
ILA~\cite{yoneda2022ila} & 26.4\std{0.5} & 3.1\std{0.1} & 57.9\std{1.3} & 1.6\std{0.2} & 22.3\std{0.4} \\
MoVie~\cite{yang2023movie} & 62.7\std{1.7} & 86.0\std{1.4} & 70.1\std{0.1} & 26.1\std{0.3} & 61.2\std{0.6} \\
\rowcolor{gray!12} \textbf{\method{} (Ours)} & \textbf{89.3}\std{2.0} & \textbf{89.7}\std{1.5} & \textbf{70.5}\std{0.1} & 42.6\std{0.3} & \textbf{73.0}\std{0.8} \\
\bottomrule
\end{tabularx}
\end{table*}

\end{document}